\documentclass[graybox]{svmult}

\usepackage{microtype}

\usepackage[font=small,skip=2pt]{caption}
\usepackage{type1cm}        
\usepackage{makeidx}         
\usepackage{graphicx}        
\usepackage{multicol}        
\usepackage[bottom]{footmisc}

\usepackage{newtxtext}       %
\usepackage{newtxmath}       

\usepackage{subcaption}

\makeindex             

\begin{document}

\title*{Knowledge distillation on regression tasks for healthcare time series using neural ordinary differential equations}
\titlerunning{Knowledge distillation for healthcare time series using neuralODE} 
\author{Cristian Diaz and David Romo-Bucheli}

\institute{Cristian Diaz \at Escuela de Física \\ Universidad Industrial de Santander (UIS) \\ \email{cristian2258039@correo.uis.edu.co}
\and David Romo-Bucheli \at Escuela de Ingeniería de Sistemas e Informática \\ Universidad Industrial de Santander (UIS)
 \\ \email{deromob@uis.edu.co}}
%
%
\maketitle
\begingroup
\renewcommand{\thefootnote}{}
\footnotetext{This preprint has been accepted for presentation at the MAPI4 conference and will be published in the Springer proceedings.}
\endgroup
\setcounter{footnote}{0}

\abstract{Foundational machine learning models trained on vast unsupervised data have advanced time-series forecasting, but their large amount of parameters increase training time and hinders deployment on limited hardware. Knowledge distillation is a method that allows to ``transfer" knowledge contained in a large cumbersome model to another, frequently lighter and with a different architecture. We propose a knowledge distillation method for time-series regression that uses a novel loss measuring the divergence between distributions of residuals: differences between student model outputs and ground truth, and differences between teacher model outputs and ground truth. We hypothesize that neural ODEs are particularly suitable for distillation in healthcare time series and that the proposed loss mitigates the influence of outliers. This approach makes effective use of teachers models on the distillation process. We evaluate neural ODE and LSTM architectures using the Times-MoE teacher on COVID-19 series from several Colombian regions(8). The experiment was carried out on the daily values of the series aiming to predict the upcoming value of the confirmed cases in the following day, using a windown size of 15 days to predict the next one. Neural ODEs outperformed LSTMs by an average of $44.86\%$, $82.45\%$, and $95.27\%$ for SMAPE, MAE, and MSE. Using the proposed batch-based loss, neural ODEs achieved additional average improvements of $4.25\%$, $0.01\%$, and $0.02\%$ in SMAPE, MAE, and MSE versus its counterpart with a robust distillation loss.}
\section{Introduction}
\label{sec:1}
Healthcare time series analysis is vital for improving medical outcomes, leading to the growing use of massive foundational models for time series forecasting ~\cite{shi_time-moe_2025, kottapalli2025foundation}. Because these foundational models require immense computational resources, knowledge distillation is utilized to transfer capabilities from a large ``teacher" model to a smaller, more efficient ``student" model ~\cite{hinton_distilling_2015}. While this technique is well-established for classification tasks, its application to regression problems remains largely underexplored in current literature ~\cite{takamoto_efficient_2020}.
This work advances knowledge distillation for regression tasks by evaluating how effectively the massive Times-MoE foundational model \cite{shi_time-moe_2025} can be distilled into smaller student architectures, specifically LSTMs \cite{hochreiter_long_1997} and NeuralODEs \cite{chen_neural_2019}. Additionally, we propose a novel loss function utilizing Kullback-Leibler (KL) divergence to align the error distributions of the teacher and student models. Our results demonstrate that NeuralODEs are highly efficient at this distillation, achieving within a $10\%$ error margin even when trained on just $3\%$ of the original Times-MoE healthcare dataset.
\section{Datasets}
\label{sec:2}
The study utilizes a diverse range of public health data, primarily a specialized subset of the Times300B dataset~\cite{shi_time-moe_2025}. This foundational dataset, which comprises 1,752 time series with a total of 459,597 time steps and sequence lengths ranging from 72 to 7,275 steps. Using a sliding window approach (window size w = 15, forecast horizon h = 1). For the distillation phase, a $3\%$ random subset of 12,999 windows was sampled from this pool and used to train students model.
\begin{table}[t]
	\centering
	\subfloat[Times300B - health time series]{
		
		\label{tab:times300b}
        \begin{tabular}{l r r}
            \hline
        \textbf{Datasets} & \textbf{Series} & \textbf{\# obser.}  \\
        \hline
        COVID Deaths  & 2 & 364\\
        Hospital  & 727  & 55,224  \\
        CDC Fluview ILINet  & 286 & 220,144   \\
        CDC Fluview NREVSS  & 108 & 56,407   \\
        Project Tycho  & 588 & 120,183  \\
        US Births & 1  & 7,275\\
        \hline
        \textbf{Total} & \textbf{2,212} & \textbf{459,597}\\
        \hline
        \end{tabular}
	}
	\subfloat[COVID19 daily infections]{
		\label{tab:covid_regiones}
    \begin{tabular}{|l|r|}
        \hline
        \textbf{Region} & \textbf{\# obser.} \\ \hline
        CALI & 406751 \\ \hline
        BOGOTA & 1888137 \\ \hline
        MEDELLIN & 550794 \\ \hline
        SANTANDER & 297532 \\ \hline
        ANTIOQUIA & 955271 \\ \hline
        VALLE & 572724 \\ \hline
        BOYACA & 131133 \\ \hline
        CUNDINAMARCA & 331338 \\ \hline
    \end{tabular}
    }
\caption{These tables show the datasets used in this study. \textbf{Left:} A subset of the Times300B dataset consisting of time series related only to health. \textbf{Right:} COVID 19 daily infections on several regions and cities of Colombia.}
\label{tab:datasets}
 \end{table}
A secondary dataset consisting of daily COVID-19 infection counts from January 2020 to January 2024 was sourced from the Colombian National Institute of Health~\cite{Datos}. This data covers several key regions including Antioquia, Bogotá, Boyacá, Cali, Cundinamarca, Medellín, Santander, and Valle del Cauca and is detailed in Table~\ref{tab:covid_regiones}. This specific dataset is reserved exclusively for the inference stage to evaluate and compare the performance of the distilled models in a real-world epidemiological context.
\section{Methodology}
\label{sec:3}
In this work we propose a methodology based on the KL divergence between the distribution of the differences between the student model $R_s$ and the real data $t$, against the distribution of the differences between the teacher model $R_t$ and the real data. A full schematic of the knowledge distillation process is depicted in Figure \ref{metodology}. In the remaining section, we describe the teacher and student models used on this study, as well as we present a new distillation loss based on the distribution of differences. We also note that the Central Limit Theorem provides theoretical support for the approximate Gaussianity of batch-wise residual as batch size grows, the distribution of batch residuals converges toward a Gaussian regardless of the underlying distribution. While we agree that a formal normality test was not conducted, performing such a test for every batch during training is computationally impractical. Our Gaussian KL thus serves as a principled, tractable surrogate for residual distribution alignment rather than a strict normality assumption.
\subsection{Teacher and student models}
\label{sec:pagestyle}
\begin{figure}[ht]
	\centering
	\subfloat[][LSTM block]{
		\label{figura_lstm}
		\includegraphics[width=0.35\textwidth]{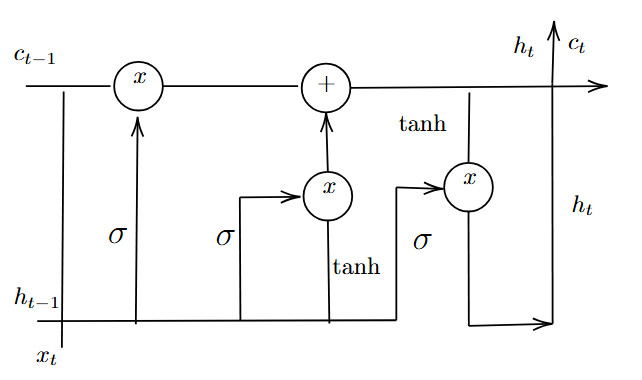}
	}
	\subfloat[][NeuralODE]{
		\label{fig:neuralode}
		\includegraphics[width=0.25\textwidth]{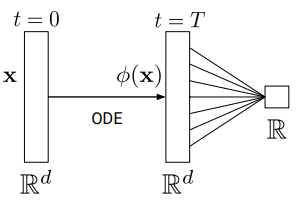}
	}
	\subfloat[][Methodology of distillation]{
		\label{metodology}
		\includegraphics[width=0.35\textwidth]{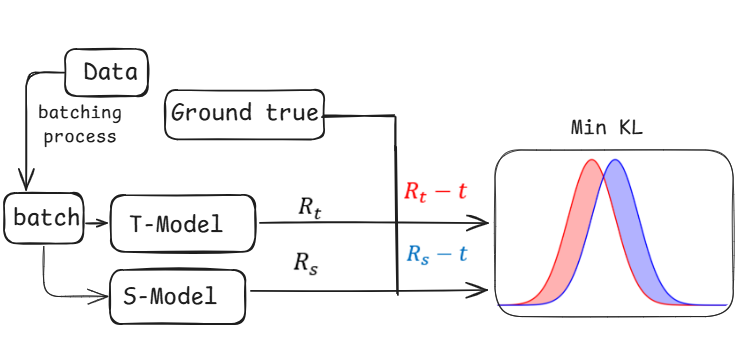}
	}
	\caption{\textbf{Left:} A LSTM recurrent neural network. \textbf{Center:} A neural ordinary differential equation architecture. Adapted from Dupont et al.~\cite{dupont2019augmented}.
    \textbf{Right:}Schematic of the proposed loss. Batched time series are used to distill knowledge. The student is trained by minimizing the difference between residual distributions.}
	\label{fig:student_models}
\end{figure}

The distillation process requires two different models: teacher and student models. Following the usual selection of the models, for the teacher we seek high capacity models, often trained on large amount of data. On the other hand, for the student we require lightweight models that are easily deployed on computationally constrained setting. 
For the teacher model, we selected the Time-MoE foundational model\cite{shi_time-moe_2025}. Time-MoE is a decoder-only, autoregressive transformer designed for zero-shot forecasting. Its backbone uses causal multi-head self-attention to process tokenized time-series inputs, and it interleaves sparse temporal Mixture-of-Experts (MoE) layers whose router (gating mechanism) activates only a subset of experts for each token. The models were pretrained on the Time-300B corpus and scaled up to billions of parameters.
Conversely, for the student model we found two alternatives. We select LSTM and neuralODE architectures for the student models because they are lightweight and their widely used on time series tasks~\cite{gaurav2025neural}.
We evaluate two distinct sequence modeling paradigms: the Long Short-Term Memory (LSTM) network \cite{hochreiter_long_1997}, a discrete-time recurrent architecture that utilizes a gated mechanism, comprising forget, input, and output gates, for regulate information flow (Figure~\ref{figura_lstm}), and Neural Ordinary Differential Equations (NODEs) \cite{chen_neural_2019}. Unlike traditional networks, NeuralODEs are continuous-depth models that parameterize the derivative of the hidden state as $\frac{dz(t)}{dt}=f(z(t),t)$, employing a numerical ODE solver and the adjoint sensitivity method to map initial states to outputs (Figure~\ref{fig:neuralode}).
\subsection{Distribution of differences based regression loss}

Traditionally, regression tasks require the computation of a function loss, such as mean square error (MSE) or mean absolute error(MAE), based on each instance prediction error. In contrast, here we propose a new approach with a loss function based on the residual distribution. First, we compute the subtraction of the student model output($R_s$) and the real data($t$) for each instance in a batch: $r_s = R_s - t$. Afterwards we compare this residual distribution with that of the residual of the master model($R_t$) predictions with respect to the real data $r_t$. Then, we estimate the whole distributions $p(x)$ and $q(x)$ of the residuals. We compare the distributions via the Kullback Leibler Divergence \cite{kl_divergence}. We further model $p(x)$ and $q(x)$ as normal distributions, simplifying the computation of KLD, as shown in the following:
{\footnotesize
\begin{equation}
D_{\mathrm{KL}}\!\big(\mathcal{N}(\mu_s,\sigma_s^2)\,\|\,\mathcal{N}(\mu_t,\sigma_t^2)\big)
= \log\!\frac{\sigma_t}{\sigma_s}
+ \frac{\sigma_s^2 + (\mu_s-\mu_t)^2}{2\,\sigma_t^2} - \frac{1}{2}
\label{eq:kl_normals}
\end{equation}
}
Here, $\mu_s$ and $\mu_t$ are the batch-wise mean residuals of the student and teacher models, respectively, and $\sigma_s$ and $\sigma_t$ are the corresponding batch-wise standard deviations.
\section{Experimental setup}
\label{sec:print}
In this section we briefly explain the experimental setup. First, we selected the method developed by Takamoto et al.~\cite{takamoto_efficient_2020} as a baseline, to handle noise, the distilled model uses two heads, learning the data ($R_s$) student output, $t$ the true label value and the teacher ($R_t$) outputs selecting between them if their difference exceeds the $L_{TOR}$ threshold $\varepsilon$ defined using robust statistics. The evaluation of the performance of the distillation methods in the time series regression task, is measured by the metrics: MAE, MSE, and SMAPE.
\begin{equation*}
\scalebox{0.8}{$
\begin{aligned}
\mathrm{MAE}=\frac{1}{n}\sum_{i=1}^n \lvert y_i-\hat y_i\rvert;\quad
\mathrm{MSE}=\frac{1}{n}\sum_{i=1}^n (y_i-\hat y_i)^2;\quad
\mathrm{SMAPE}=\frac{100}{n}\sum_{i=1}^n \frac{2\lvert y_i-\hat y_i\rvert}{\lvert y_i\rvert + \lvert\hat y_i\rvert}; \\
L_{TOR}=
\begin{cases}
\|R_s - t\|_2^{2}, & |t-R_t|<\varepsilon,\\
f(R_s - R_t), & |t-R_t|>\varepsilon.
\end{cases}
\end{aligned}
$}
\end{equation*}
\subsection{Architecture details}
For the experimental setup, we compared an LSTM architecture ($10,451$ parameters) with a NeuralODE ($151$ parameters), both utilizing $50$ hidden units and trained with identical hyperparameters. Following the distillation framework in \cite{hinton_distilling_2015}, knowledge was distilled using only $3\%$ of the available data with a sliding window $L=15$, horizon $h=1$, and batch size $B=128$. While the NeuralODE is significantly more parameter-efficient, it exhibited a $2.5\times$ increase in inference latency compared to the LSTM, this latency gap arises because NeuralODEs rely on adaptive ODE solvers that require multiple sequential forward evaluations of the network per step, whereas LSTMs execute a fixed number of highly optimized matrix operations that benefit from efficient GPU parallelism.
\subsection{Results}
\begin{figure}[ht]
	\centering

    \subfloat[][Predictions]{
		\label{fig:predictions}
		\includegraphics[width=0.53\textwidth]{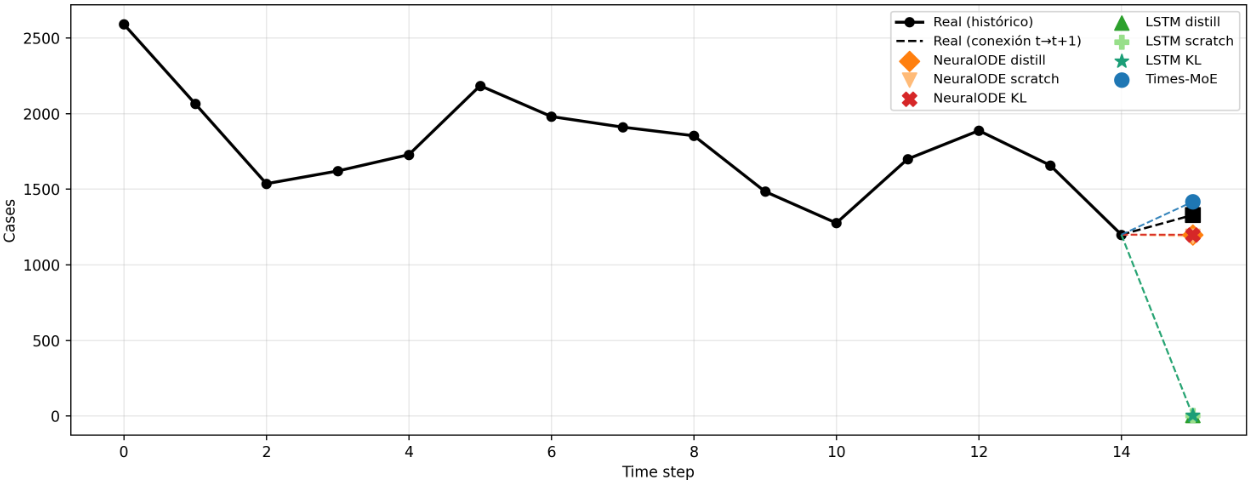}
	}
	\subfloat[][SMAPE results]{
		\label{fig:smape_res}
		\includegraphics[width=0.43\textwidth]{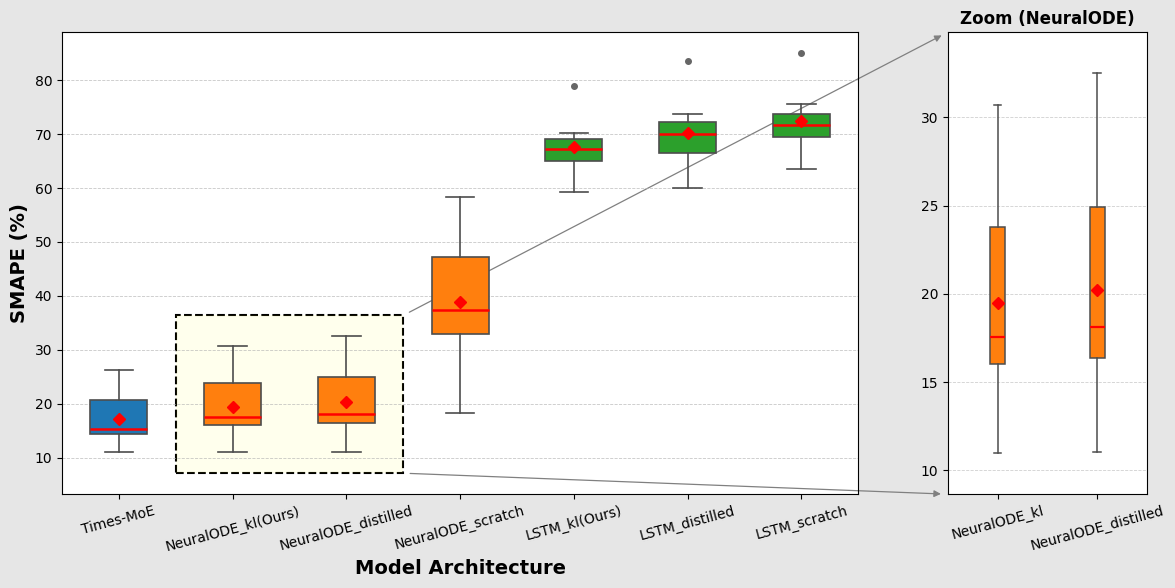}
	}
	
	\caption{\textbf{Left:} Example of prediction task. \textbf{Right:} Boxplot of the SMAPE metric comparing foundational, from-scratch, and distilled models.}
	\label{fig:results}
\end{figure}
In general, classical recurrent network architectures, such as LSTM, fail to accurately capture the dynamics of COVID-19 time series, likely due to the series' low regularity and high volatility. In contrast, models based on Neural ODE consistently demonstrate superior performance even in their base version without distillation figure \ref{fig:predictions}. The ODE neural model distilled with KL achieves superior performance compared to its counterpart distilled with robust statistics~\cite{takamoto_efficient_2020} as shown in ~\ref{fig:smape_res}. 
\label{sec:page}
\begin{table}[h!]
\centering
\caption{Average results per model across all regions}
\scriptsize
\begin{tabular}{l c c c c c c c}
\hline
\textbf{Metric} & \textbf{$LSTM$} & \textbf{$LSTM$-d} & \textbf{$LSTM$-KL-d} & \textbf{$NeuralODE$} & \textbf{$NeuralODE$-d} & \textbf{$NeuralODE$-KL-d} & \textbf{$Times$-MoE} \\
\hline
\textbf{SMAPE} & 72.12 & 70.04 & 67.83 & 39.77 & 20.13 & 19.29 & 18.28 \\
\textbf{MSE}   & 910.66 & 909.33 & 908.73 & 43.24 & 42.89 & 42.88 & 42.43 \\
\textbf{MAE}   & 438.13 & 437.25 & 436.01 & 76.91 & 75.42 & 75.41 & 77.94 \\
\hline
\end{tabular}
\end{table}
All models in Table 2, including TimesMoE, operate in a zero-shot regime on the Colombian COVID-19 dataset: the teacher model was never fine-tuned on this data. In most of the experiments the teacher outperforms the student. However, under the zero-shot condition, it is not $100\%$ guaranteed that the teacher always outperforms the student, and slightly superior performance is observed for the NeuralODE-KL-d in Table 2.
\section{Conclusions}
In this work we leverage on batch statistics from the residuals to formulate a loss that exploits foundational models in the training of lighter models via knowledge distillation. We also focused on Knowledge distillation for regression tasks in time series, which is a relatively underexplored topic. First, we investigated the feasibility of using the neural ODEs and LSTM recurrent network models for distillation in time series models. Our results showed better performance for the neural odes model. Additionally, we also reported the results for both architectures using our new formulation of the loss function based on the distribution of the residues. In both architectures, the residuals batch based loss improved the performance.The proposed method highlights the idea of batch loss for training models in temporal regression tasks, future work will propose developing a specific mathematical formalism for the loss function in time series and establishing a clear methodological framework for distillation in regression problems. We also plan to perform time stability analyses, residual studies, and computational cost assessments to validate the robustness and training time. 

\end{document}